\documentclass[10pt,twocolumn,letterpaper]{article}

\usepackage{cvpr}              % Camera-ready version
\newcommand{\PAR}[1]{\vspace{-0.2eM}\vskip4pt \noindent{\bf #1}}
\usepackage{multirow} 
\usepackage{float}

\usepackage{twemojis}

\definecolor{cvprblue}{rgb}{0.21,0.49,0.74}
\usepackage{colortbl}
\usepackage[pagebackref,breaklinks,colorlinks,allcolors=cvprblue]{hyperref}

\def\confName{CVPR}
\def\confYear{2027}

\title{SkipDreaming: Renderless Closed-Loop Training for End-to-End Driving}

\author{
\begin{tabular}[t]{c}
Edoardo Palladin$^{1,2}$ \hspace{1eM}
Parker Ewen$^{1}$ \hspace{1eM}
Dmitriy Rivkin$^1$ \\
Behdad Chalaki$^1$ \hspace{1eM}
Mario Bijelic$^{1,3}$ \hspace{1eM} 
Felix Heide$^{1,3}$ 
\end{tabular}\\[0.2em]
\begin{tabular}[t]{c}
\small{$^1$Torc Robotics} \qquad \quad
\small{$^2$Zuse Institute Berlin} \qquad \quad
\small{$^3$Princeton University} \qquad \quad
\end{tabular}
}

\makeatletter
\patchcmd{\@maketitle}{\vspace*{24pt}}{\vspace*{10pt}}{}{
  \PackageError{main}{Could not adjust CVPR title spacing}{}
}
\makeatother
\AddToHook{cmd/@maketitle/after}{\vspace{-12pt}}

\begin{document}

\maketitle

\suppressfloats[t]
\begin{figure}[t]
  \vspace*{8pt}
  \centering
  \includegraphics[width=\columnwidth]{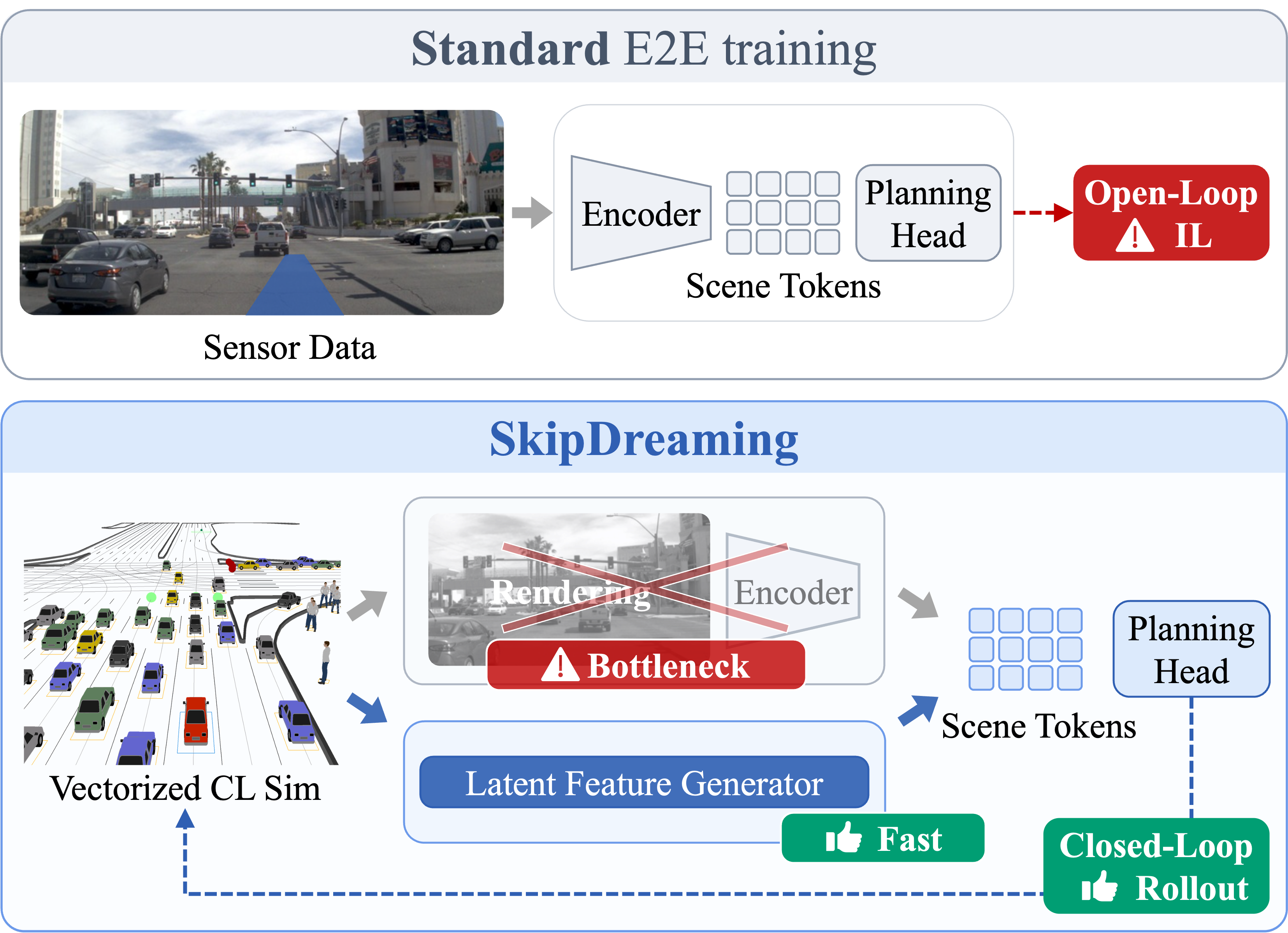}
  \caption{\emph{SkipDreaming} removes the visual bottleneck from closed-loop training of E2E models. Instead of rendering camera observations and re-encoding them at every step, it maps structured simulator states directly into the pretrained driving model's perceptual feature space. The planning head acts on these predicted features, and its trajectory advances the simulator, preserving closed-loop interaction without images.}
  \label{fig:teaser}
  \vspace{-8pt}
\end{figure}

\begin{abstract}

End-to-end (E2E) autonomous driving models map raw sensor observations directly to actions, reducing reliance on hand-designed interfaces between perception, prediction, and planning. 
Scaling their training in closed-loop (CL) simulation requires synthesizing these observations through video world models or neural rendering and re-encoding sensor information at every step, incurring in substantial computational costs, limiting training scale.

We introduce SkipDreaming, a renderless CL simulation approach that skips pixel-level rendering with direct synthesis of the driving model’s perceptual latents.
We first train a perceptual encoder on open-loop data, then learn a state-conditioned feature model that predicts its latent representations from simulator states $s$.
In a high-throughput vectorized physics simulator, we train a privileged state-based teacher policy $\pi_{\mathrm{exp}}$ with reinforcement learning (RL) for over 15 billion agent steps.
We then distill this teacher into the E2E model's trajectory head  $f_T$  with closed-loop DAgger: the student drives in the simulator, the feature model supplies its perceptual features $\phi'$, and the teacher provides target trajectories at the states the student visits. No image is rendered or encoded during training.
On the NAVSIM v2 benchmark, SkipDreaming improves EPDMS from 48.3 to 52.3 for DrivoR and from 47.4 to 50.8 for DrivoR-BEV.
On HUGSIM, it achieves a planned HD-Score of 0.395 and the highest realized HD-Score (0.426). Project page available at: \href{https://torc-ai.github.io/SkipDreaming}{torc-ai.github.io/SkipDreaming}.

\vspace{-1.0em}
\end{abstract}

\section{Introduction}
End-to-end (E2E) driving systems map sensor observations to trajectories through shared perceptual representations~\cite{hu2023_uniad,jiang2023vad,chen2024vadv2,chitta2022transfuserimitationtransformerbasedsensor,Weng2024paradrive,jia2025drivetransformer,kirby2026drivor}. Advances in trajectory modeling~\cite{li2024hydramdpendtoendmultimodalplanning,liao2025diffusiondrive,jiang2025transdiffuserdiversetrajectorygeneration,xing2025goalflowgoaldrivenflowmatching,huang2025drivegptscalingautoregressivebehavior} and visual and language representations~\cite{tian2024drivevlmconvergenceautonomousdriving,renz2024carllavavisionlanguagemodels,zhou2025autovlavisionlanguageactionmodelendtoend,nvidia2026alpamayor1bridgingreasoningaction,rowe2025poutinevisionlanguagetrajectorypretrainingreinforcement,bartoccioni2025vavimvavam} have broadened their capabilities. Reliable driving, however, requires handling the consequences of the policy's own decisions. Training this behavior at scale through CL interaction remains challenging when every simulation step requires generating sensor data and encoding it through the perception backbone.

Learning from logged demonstrations provides limited preparation for this interaction. During training, the policy observes states visited by an expert; at deployment, its own actions determine future observations. Small errors can therefore compound and move the vehicle into states poorly represented in the training data~\cite{ross2011dagger,codevilla2019limitations}. Strong open-loop scores do not reliably establish closed-loop driving ability~\cite{codevilla2018offline,zhou2024hugsimrealtimephotorealisticclosedloop}, and benchmark analyses reveal that competitive scores can depend heavily on ego status or location-specific memories rather than the current traffic scene~\cite{li2024egostatus,loewens2026drivingonmemory}. CL training addresses this distribution mismatch by letting the policy learn at states reached through its own actions.

Self-play demonstrates that this interactive learning can scale when experience is inexpensive to generate~\cite{cusumano2025gigaflow,cornelisse2025scalingselfplay,chang2026spacer,qiu2026phase}. By simulating agent dynamics in structured scenes, efficient simulators support large-scale training of reactive driving behavior~\cite{kazemkhani2025gpudrive,pufferdrive2025github}. The difficulty is carrying this efficiency over to camera-based E2E policies: their planning heads consume learned perceptual features, whereas these simulators expose only structured scene states.

Bridging this gap through images introduces two recurring costs: synthesizing visual observations and encoding them with a perception backbone. Generative models can synthesize driving images and videos~\cite{wen2024panacea,hu2023gaia1generativeworldmodel,russell2025gaia2controllablemultiviewgenerative,gao2024magicdrivestreetviewgeneration,10.1609/aaai.v39i10.33130,ren2025cosmosdrivedreamsscalablesyntheticdriving} and provide observations for CL simulation~\cite{yang2025drivearena}; neural rendering reconstructs sensor views from recorded scenes~\cite{tonderski2024neurad,hess2024splatad,zhou2024hugsimrealtimephotorealisticclosedloop}. Even when simplified rendering reduces the cost of image synthesis~\cite{rowe2026gigapixel,yin2026pictura}, each observation still passes through the visual encoder before the policy can act. These repeated operations limit the experience available under a fixed training budget, motivating a simulation that supplies the planning head's latent features directly.

We introduce \emph{SkipDreaming}, a framework for scalable closed-loop training that bypasses rendering and visual encoding by operating directly in the E2E model's perceptual feature space. Separately learned perception and behavior require alignment before they can be combined~\cite{rowe2026gigapixel,xiong2026terratransfer}.
We instead directly take the pretrained encoder’s representation as the fixed alignment target and learn to map simulator states into it. This preserves the learned perceptual interface used at deployment while allowing behavior to improve through simulated interaction.

Starting from an E2E model trained on recorded sensor data, we freeze its perception encoder and train a feature model on paired simulator states and encoder features. We also train a privileged reinforcement learning (RL) teacher on structured states in a vectorized simulator. During closed-loop training, the simulator advances in response to the student’s trajectories, the feature model supplies the planning head’s inputs, and DAgger ~\cite{ross2011dagger} provides teacher targets at the states the student visits, from a privileged RL teacher trained on the vectorized structured simulator states. Surrounding agents follow logged trajectories during this stage.
At deployment, the original perception backbone supplies features from camera observations.

Our contributions are threefold:
\begin{itemize}
    \item We introduce a renderless closed-loop training framework that couples a vectorized physics simulator with a state-conditioned generator of the pretrained perceptual features, removing image synthesis and backbone inference.
    \item We develop a training pipeline that distills a privileged RL teacher into an E2E planning head through closed-loop interaction in the learned feature space, retaining the original perception encoder for deployment.
    \item We quantify feature fidelity and simulation throughput, and validate transfer to camera inputs on NAVSIM v2 and HUGSIM. We improve NAVSIM v2 EPDMS from 48.3 to 52.3 for DrivoR and from 47.4 to 50.8 for DrivoR-BEV over their imitation-trained counterparts, and achieve the highest realized HUGSIM HD-Score among the compared methods (0.426), with a planned score of 0.395.
\end{itemize}

\section{Related Work}

\PAR{End-to-End Driving}
Modular driving systems decompose the task into perception, prediction, and planning~\cite{chen2015deepdrivinglearningaffordancedirect,8317797},
connected through predefined representations such as object boxes and trajectories allowing each module to be optimized independently. However, joining modules with different training objectives can introduce information loss and accumulation of errors~\cite{hu2023_uniad,chen2024endtoendautonomousdrivingchallenges}.

E2E approaches such as UniAD~\cite{hu2023_uniad} and VAD~\cite{jiang2023vad,chen2024vadv2} jointly optimize driving objectives to mitigate these limitations. TransFuser~\cite{chitta2022transfuserimitationtransformerbasedsensor} and PARA-Drive~\cite{Weng2024paradrive} use auxiliary tasks to learn shared features without requiring them during planning. DriveTransformer~\cite{jia2025drivetransformer} simplifies processing through parallel task queries, sparse sensor attention, and temporal streaming. DrivoR~\cite{kirby2026drivor} compresses camera features into register tokens for trajectory generation and scoring. Hydra-MDP~\cite{li2024hydramdpendtoendmultimodalplanning} distills multimodal planning from human and rule-based teachers, while DiffusionDrive~\cite{liao2025diffusiondrive}, TransDiffuser~\cite{jiang2025transdiffuserdiversetrajectorygeneration}, and GoalFlow~\cite{xing2025goalflowgoaldrivenflowmatching} use generative models to represent multiple plausible driving trajectories.

Vision-language-action (VLA) models incorporate semantic knowledge into driving policies~\cite{Yang_2025}. Hierarchical approaches use language-based decisions as high-level commands~\cite{tian2024drivevlmconvergenceautonomousdriving}, while VLA models connect visual and language representations to driving~\cite{renz2024carllavavisionlanguagemodels,zhou2025autovlavisionlanguageactionmodelendtoend,huang2025drivegptscalingautoregressivebehavior}. Recent methods add reasoning and RL post-training~\cite{nvidia2026alpamayor1bridgingreasoningaction,rowe2025poutinevisionlanguagetrajectorypretrainingreinforcement}. Video-generative pretraining offers complementary representations: VaViM learns driving dynamics through autoregressive video prediction, and VaVAM uses them to generate trajectories through imitation learning~\cite{bartoccioni2025vavimvavam}.

\PAR{Imitation vs Reinforcement Learning}
Many E2E driving approaches use imitation learning (IL) in open loop (OL) to mimic a human driver, a rule-based planner~\cite{li2024hydramdpendtoendmultimodalplanning}, or a privileged RL agent \cite{li2024think,jia2024bench}. Large-scale datasets such as nuScenes~\cite{caesar2020nuscenesmultimodaldatasetautonomous}, WOD~\cite{sun2020scalabilityperceptionautonomousdriving, xu2025wode2ewaymoopendataset}, Argoverse 2~\cite{wilson2021argoverse2}, nuPlan~\cite{caesar2022nuplanclosedloopmlbasedplanning}, MAN TruckScenes~\cite{fent2024mantruckscenes} and TruckDrive~\cite{ghilotti2026truckdrivelongrangeautonomoushighway} 
have driven progress in perception, prediction, and planning. 

Data scaling studies show how data quantity affects OL and CL performance~\cite{naumann2025datascaling}. However, logged demonstrations do not expose the policy to the consequences of its own decisions. During CL deployment, actions affect future observations, and small errors can lead to states poorly represented in training~\cite{codevilla2019limitations,KarkusBeyondBC}. Dataset aggregation and augmentations extend training supervision beyond logs~\cite{ross2011dagger,feng2025rap}. Causal confusion can also produce spurious dependencies between observations and expert actions that fail under intervention~\cite{dehaan2019causalconfusion}.

RL learns behavior through interaction and task rewards. Learning to Drive in a Day~\cite{kendall2018learningdriveday} provides an early example of learning a policy through trial and error. Many approaches use structured or vectorized observations to study interaction without visual rendering~\cite{tian2025directposttrainingpreferencealignment,isele2018navigatingoccludedintersectionsautonomous,Saxena_2020,harmel2024scalingneedautonomousdriving,Yavas2023ARR,
jaeger2025carl}.
For visual policies, RAD~\cite{gao2025radtrainingendtoenddriving} performs RL in reconstructed 3D Gaussian Splatting environments, ReconDreamer-RL~\cite{ni2025recondreamerrlenhancingreinforcementlearning} uses diffusion-based reconstruction, and EvaDrive~\cite{jiao2025evadriveevolutionaryadversarialpolicy} combines CL training with adversarial policy optimization.

RL teachers allow to transfer behavior learned through interaction to camera-based policies. ROACH~\cite{zhang2021roach} trains an RL coach on bird's-eye-view observations to supervise a visual policy. Gigapixel~\cite{rowe2026gigapixel} combines simplified perspective rendering with self-play DAgger to train a pixel-based student from a privileged RL teacher, followed by perception adaptation to real sensor observations. TerraTransfer~\cite{xiong2026terratransfer} aligns a pretrained visual encoder with a policy learned through vectorized self-play using action and latent supervision instead of logged expert trajectories.

These approaches separate visual representation learning from interactive behavior learning, while providing a camera-based policy at deployment.

\PAR{Closed Loop Simulations}
Simulation enables repeated interaction without recording new sensor data for each rollout. Simulators such as nuPlan~\cite{caesar2022nuplanclosedloopmlbasedplanning}, Waymax~\cite{gulino2023waymaxaccelerateddatadrivensimulator}, GPUDrive~\cite{kazemkhani2025gpudrive}, and PufferDrive~\cite{pufferdrive2025github} operate on structured scene states. Nocturne~\cite{vinitsky2022nocturne} additionally models partial observability through visibility-constrained vector observations. Self-play approaches learn reactive multi-agent driving behavior~\cite{cusumano2025gigaflow,cornelisse2025scalingselfplay,chang2026spacer,qiu2026phase}. Policies trained on these inputs require an additional representation or transfer step to operate from camera images. NAVSIM provides complementary evaluation through pseudo-closed-loop scoring~\cite{dauner2024navsimdatadrivennonreactiveautonomous,loewens2026drivingonmemory}.

CARLA~\cite{Dosovitskiy17} and MetaDrive~\cite{li2022metadrivecomposingdiversedriving} use computer graphics to render camera observations, but transferring visual policies to real data remains challenging. AlpaSim~\cite{alpasim_2025}, NeuroNCAP~\cite{ljungbergh2024neuroncap}, and HUGSIM~\cite{zhou2024hugsimrealtimephotorealisticclosedloop} use neural scene representations to reconstruct recorded environments. These methods improve visual realism, but coverage depends on reconstructed scenes, and rendering far from recorded trajectories remains challenging.

Generative approaches like GAIA~\cite{hu2023gaia1generativeworldmodel,russell2025gaia2controllablemultiviewgenerative}, MagicDrive~\cite{gao2024magicdrivestreetviewgeneration}, Cosmos-Drive-Dreams~\cite{ren2025cosmosdrivedreamsscalablesyntheticdriving}, and DriveDreamer-2~\cite{10.1609/aaai.v39i10.33130} synthesize images and videos to extend the recorded driving data. DriveArena~\cite{yang2025drivearena} closes the loop between traffic simulation and visual generation, while ReSim~\cite{yang2025resim} combines real logs with simulated non-expert trajectories to improve conditioning outside the demonstration distribution. CL use requires spatial and temporal consistency as the policy changes the scene, while preserving control over agent motion and interactions.
 
Finally, latent world models learn compact representations and predict their evolution for driving and planning~\cite{10.5555/3600270.3601775,li2025enhancingendtoendautonomousdriving,li2024think,zheng2025world4driveendtoendautonomousdriving}. DINO-WM~\cite{dinowm} learns dynamics over pretrained visual features for planning without reconstructing images. Popov et al.~\cite{popov2025mitigatingcovariateshiftimitation} use a latent generative world model to train recovery from states outside the demonstration distribution. These methods need to learn the dynamics in latent space. Our approach uses a physical simulator to evolve states and a state-conditioned generator to predict features aligned with a pretrained perception backbone. The head trains in CL without rendering or encoding images.

\section{Method}
\label{sec:method}

\begin{figure*}[t]
    \centering
    \includegraphics[width=\textwidth]{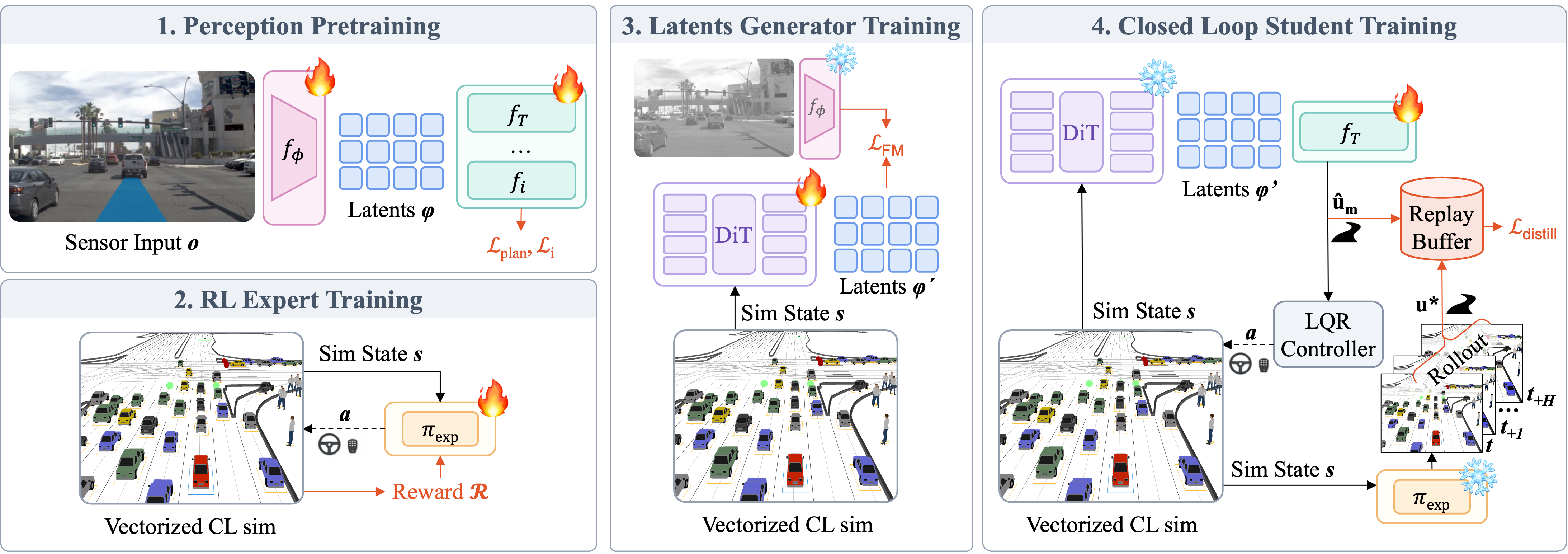}
    \vspace{-8pt}
    \caption{\emph{SkipDreaming}. The four panels show E2E pre-training (1), RL expert training (2), latent feature model training (3), and closed-loop planning distillation (4). Scorer alignment (Sec.~\ref{sec:scoring_adaptation}) is not pictured. Sensor observations $\mathbf{o}$ are encoded by $f_\phi$ into features $\phi$; the state-conditioned model $G_\theta$, instantiated by the illustrated DiT, predicts features $\phi'$ in the same space. The loss symbols denote the objectives of the corresponding stages, and $\mathcal{R}$ denotes the expert's reward $r$. Flames and snowflakes indicate trainable and frozen modules, respectively. At deployment, the planning head $f_T$ consumes features from $f_\phi$.}
    \label{fig:method_fig}
\end{figure*}

In this section, we present \emph{SkipDreaming}, illustrated in Figure~\ref{fig:method_fig}. We introduce the preliminaries in Sec.~\ref{sec:method_preliminaries}, describe the E2E model in Sec.~\ref{sec:method_e2e_model}, then cover simulation and latent feature generation in Sec.~\ref{sec:latent_world_model}. Sec.~\ref{sec:method_training} details training.

\subsection{Preliminaries}
\label{sec:method_preliminaries}
We distinguish the simulator state $s\in\mathcal{S}$, containing scene geometry and agent states, from sensor observations $\mathbf{o}\in\mathcal{O}$. At simulator step $k$, a low-level action $a_k\in\mathcal{A}$ induces the transition
\begin{equation}
    s_{k+1}\sim P(\cdot\mid s_k,a_k),
    \label{eq:simulator_transition}
\end{equation}
where $P$ includes the evolution of surrounding agents. A planning decision at $t$ may span multiple simulator steps.

The perception encoder $f_\phi$ produces features $\phi\in\Phi$, where $\Phi\subseteq\mathbb{R}^{d_\phi}$ and $d_\phi$ counts the scalar feature entries. Features computed from sensor observations are denoted by $\phi$ and features predicted from simulator states by $\phi'$; token arrays are flattened only for mathematical notation. We use $\mathbb{E}$ for expectation and $\|\cdot\|_1$ and $\|\cdot\|_2$ for the vector L1 and Euclidean norms. Network architectures and training settings are specified in Sec.~\ref{sec:implementation}.
\subsection{E2E Model}
\label{sec:method_e2e_model}
The E2E model consists of the perception encoder $f_\phi$, a trajectory head $f_T$, and a scorer $f_S$. The E2E trajectory predictor composes the encoder and trajectory head:
\begin{equation}
\begin{aligned}
    \mathbf{U}_t
        &=\pi_{\mathrm{E2E}}(\mathbf{o}_t,\mathbf{h}_t)=f_T(f_\phi(\mathbf{o}_t),\mathbf{h}_t).
\end{aligned}
\label{eq:e2e_components}
\end{equation}
Here $\phi_t=f_\phi(\mathbf{o}_t)$ denotes the perceptual features and $\mathbf{h}_t$ denotes the auxiliary inputs supplied by the base model: ego state (velocity, acceleration, length, width), high-level command (straight, left, right or unknown) and reward conditioning parameters. The proposal tensor $\mathbf{U}_t=(\mathbf{u}^{(m)}_t)_{m=1}^{M}$ contains $M$ trajectories, each comprising $H$ future poses $\mathbf{u}^{(m)}_{t,h}=(x,y)\in\mathbb{R}^2$ in the current ego frame where $x,y$ specify position. The scorer $f_S$ assigns a scalar score $q_{t,m}$ to each proposal, and the highest-scoring trajectory is selected for execution:
\begin{equation}
\begin{aligned}
    \mathbf{q}_t &= f_S(\phi_t,\mathbf{h}_t,\mathbf{U}_t),\\
    m_t &= \underset{m\in\{1,\ldots,M\}}{\arg\max}\ q_{t,m},\\
    \widehat{\mathbf{u}}_t &=\mathbf{u}^{(m_t)}_t.
\end{aligned}
\label{eq:proposal_selection}
\end{equation}
The encoder and heads are general function approximators; their concrete implementations are given in Sec.~\ref{sec:e2e_model}.

\subsection{Simulation and Latent Feature Generation}
\label{sec:latent_world_model}
SkipDreaming pairs high-throughput dynamic simulation~\cite{pufferdrive2025github} with a learned observation model. A state conditioner $\mathcal{E}_\eta$ with parameters $\eta$ maps the simulator state $s$ to conditioning features $c_s$. A feature model $G_\theta$ with parameters $\theta$ maps this conditioning to the E2E feature space:
\begin{equation}
\begin{aligned}
    c_s &= \mathcal{E}_\eta(s),\\
    \phi' &= G_\theta(c_s,\epsilon),
        \qquad \epsilon\sim p_\epsilon.
\end{aligned}
\label{eq:state_to_feature}
\end{equation}
The distribution $p_\epsilon$ supplies the feature model's noise input. The state autoencoder, feature-learning objective, and sampling rule are defined in Sec.~\ref{sec:feature_training}.

In closed-loop simulation, the same trajectory and scoring heads operate on predicted features:
\begin{equation}
\begin{aligned}
    \phi'_t &= G_\theta(\mathcal{E}_\eta(s_t),\epsilon_t),\\
    \mathbf{U}_t &= f_T(\phi'_t,\mathbf{h}_t),\\
    \mathbf{q}_t &= f_S(\phi'_t,\mathbf{h}_t,\mathbf{U}_t),\\
    s_{t+1}&\sim P_{\mathrm{exec}}
        (\cdot\mid s_t,\widehat{\mathbf{u}}_t).
\end{aligned}
\label{eq:latent_closed_loop}
\end{equation}
The trajectory $\widehat{\mathbf{u}}_t$ is selected from $\mathbf{U}_t$ using the scores $\mathbf{q}_t$ as in Eq.~\ref{eq:proposal_selection}. Here $P_{\mathrm{exec}}$ combines trajectory tracking with physical transitions under $P$ until the next planning decision. Rollouts skip rendering and backbone inference.

\subsection{Training}
\label{sec:method_training}
In the following section, we describe each training stage.

\subsubsection{E2E Pre-training}
\label{sec:e2e_pretraining}
Let $\mathcal{D}_{\mathrm{sup}}$ contain sensor observations $\mathbf{o}$, any auxiliary inputs $\mathbf{h}$, and supervised targets $\mathbf{y}=(y_i)_{i\in\mathcal{I}}$. The index set $\mathcal{I}$ contains the tasks supported by the base model, such as object detection, semantic segmentation, and planning. With task predictor $f_i$ and supervised loss $\ell_i$, we optimize the encoder and task heads using
\begin{equation}
    \mathcal{L}_{\mathrm{E2E}}
    =\mathbb{E}_{(\mathbf{o},\mathbf{h},\mathbf{y})
                  \sim\mathcal{D}_{\mathrm{sup}}}
       \left[\sum_{i\in\mathcal{I}}
       \ell_i\!\left(f_i(f_\phi(\mathbf{o}),\mathbf{h}),y_i\right)
       \right].
    \label{eq:e2e_pretraining}
\end{equation}
 The task losses and encoder architecture follow the selected E2E model (Sec.~\ref{sec:e2e_model}). After pre-training, we freeze $f_\phi$ to define the feature targets for the remaining stages.

\subsubsection{RL Expert Training}
\label{sec:teacher_training}
The privileged expert $\pi_{\mathrm{exp}}(a\mid o^\star)$ predicts low-level actions from $o^\star=\mathcal{O}_{\mathrm{exp}}(s)$, where $\mathcal{O}_{\mathrm{exp}}$ extracts ego, map, and surrounding-agent information. With discount factor $\gamma\in[0,1)$ and initial-state distribution $\rho_0$, we maximize
\begin{equation}
\begin{aligned}
    J(\pi_{\mathrm{exp}})
      &=\mathbb{E}_{\pi_{\mathrm{exp}},P,\rho_0}
       \left[\sum_{k=0}^{\infty}\gamma^k r(s_k,a_k)\right],\\
    r(s,a)&=r_{\mathrm{ego}}(s,a)+r_{\mathrm{map}}(s,a)
            +r_{\mathrm{agents}}(s,a).
\end{aligned}
\label{eq:expert_objective}
\end{equation}
The expectation is taken over $s_0\sim\rho_0$ and $a_k\sim\pi_{\mathrm{exp}}(\cdot\mid\mathcal{O}_{\mathrm{exp}}(s_k))$ with transitions governed by Eq.~\ref{eq:simulator_transition}. The reward terms encourage ego progress, goal attainment and comfort, road compliance, and safe interactions. Surrounding agents are controlled in mixed play: a fraction replay their logged trajectories and the rest are driven by copies of the policy. Reward weights are sampled per agent and supplied to the expert as conditioning, exposing it to diverse surrounding behaviors.
We freeze the expert before planning distillation.

\subsubsection{Latent Feature Model Training}
\label{sec:feature_training}
In this section, we describe how we encode simulator states and train the latents generator.

\PAR{State autoencoding.}
We encode the vectorized state $\mathbf{x}_s=(\mathcal{V}^{l},\mathcal{V}^{o},\mathbf{A})$, comprising lane vectors, agent states, and lane connectivity. The encoder predicts independent Gaussian token posteriors $q_\eta(z_i^\kappa\mid\mathbf{x}_s)$, where $\kappa\in\{l,o\}$ denotes token type and $i$ indexes its $N_\kappa$ tokens. Their product defines $q_\eta(z\mid\mathbf{x}_s)$ over the latent token collection $z$. We train the encoder and decoder $\mathcal{D}_\xi$ on states $\mathcal{D}_{\mathrm{state}}$ with
\begin{equation}
\begin{aligned}
    \mathcal{L}_{\mathrm{AE}}
      &=\mathbb{E}_{s\sim\mathcal{D}_{\mathrm{state}}}
        \left[
        \mathbb{E}_{z\sim q_\eta(\cdot\mid\mathbf{x}_s)}
          \ell_{\mathrm{rec}}(\mathcal{D}_\xi(z),\mathbf{x}_s)
          +\beta\ell_{\mathrm{KL}}(s)\right],\\
    \ell_{\mathrm{KL}}(s)
      &=\sum_{\kappa\in\{l,o\}}\frac{1}{N_\kappa}
        \sum_{i=1}^{N_\kappa}
        D_{\mathrm{KL}}\!\left(
        q_\eta(z_i^\kappa\mid\mathbf{x}_s)
        \,\|\,\mathcal{N}(0,\mathbf{I})\right).
\end{aligned}
\label{eq:state_ae_loss}
\end{equation}
Here $\ell_{\mathrm{rec}}$ combines attribute, semantic-type, and connectivity reconstruction losses, $D_{\mathrm{KL}}$ is the Kullback--Leibler divergence, $\mathcal{N}(0,\mathbf{I})$ is a standard Gaussian, and $\beta\geq0$ weights regularization. We freeze the encoder and condition feature prediction on its posterior means $\mu_\eta(\mathbf{x}_s)$ and ego status $\mathbf{e}_s$:
\begin{equation}
    c_s=\mathcal{E}_\eta(s)
       =\bigl(\mu_\eta(\mathbf{x}_s),\mathbf{e}_s\bigr).
    \label{eq:state_conditioning}
\end{equation}

\PAR{Feature matching.}
Let $\mathcal{D}_{\mathrm{pair}}$ contain simulator states $s$ paired with sensor observations $\mathbf{o}$ of the same scene. The frozen perception encoder supplies targets $\phi=f_\phi(\mathbf{o})$. In our flow-matching formulation, we independently sample $\epsilon\sim\mathcal{N}(0,\mathbf{I})$ and flow time $\tau\sim p_\tau$ on $[0,1]$, and form
\begin{equation}
    \phi_\tau=(1-\tau)\epsilon+\tau\phi.
    \label{eq:feature_flow_path}
\end{equation}
 A conditional velocity model $v_\theta$ learns the target velocity $\phi-\epsilon$ through
\begin{equation}
    \mathcal{L}_{\mathrm{FM}}(\theta)
      =\mathbb{E}_{s,\mathbf{o},\tau,\epsilon}\left[
        \frac{\left\|v_\theta(\phi_\tau,\tau,c_s)
                     -(\phi-\epsilon)\right\|_2^2}{d_\phi}
        \right],
\label{eq:feature_flow_loss}
\end{equation}
where $(s,\mathbf{o})\sim\mathcal{D}_{\mathrm{pair}}$. Sampling defines the feature generator by integrating the learned velocity field:
\begin{equation}
\begin{aligned}
    \frac{\mathrm{d}\varphi_\tau}{\mathrm{d}\tau}
      &=v_\theta(\varphi_\tau,\tau,c_s),\qquad \varphi_0=\epsilon, 
    G_\theta(c_s,\epsilon)&=\varphi_1 .
\end{aligned}
\label{eq:feature_flow_sampling}
\end{equation}
where $\varphi_\tau$ is the sampled trajectory at $\tau$, and $G_\theta(c_s,\epsilon)$ denotes the features generated by the sampling process.

\subsubsection{Closed-Loop Planning Distillation}
\label{sec:planning_distillation}
We train the planning head by dataset aggregation (DAgger)~\cite{ross2011dagger} using the loop in Eq.~\ref{eq:latent_closed_loop}. The student controls the ego vehicle, while surrounding agents replay their logged trajectories. At each visited state $s_t$, a counterfactual expert rollout supplies a target trajectory:
\begin{equation}
    \mathbf{u}^{*}_t
      =\operatorname{Rollout}_{H}(\pi_{\mathrm{exp}},s_t).
    \label{eq:expert_trajectory_target}
\end{equation}
The operator $\operatorname{Rollout}_{H}$ executes the frozen expert in a copy of $s_t$ and returns $H$ poses at the student's prediction times in the same ego frame as $\mathbf{U}_t$. The live environment remains under student control. We retain complete expert rollouts without collisions or off-road violations, excluding states where the student has already failed. Accepted tuples $(\phi'_t,\mathbf{h}_t,\mathbf{u}^{*}_t)$ are stored in replay buffer $\mathcal{D}_n$, where $n$ is the optimization step.
For each proposal $m$, we define the mean pose-wise error
\begin{equation}
    \ell_m
      =\frac{1}{H}\sum_{h=1}^{H}
        \left\|\mathbf{u}^{(m)}_{t,h}
                    -\mathbf{u}^{*}_{t,h}\right\|_1 .
    \label{eq:proposal_error}
\end{equation}
The planning head minimizes the annealed winner-takes-all objective
\begin{equation}
\begin{aligned}
    \mathcal{L}_{\mathrm{distill}}
      &=\mathbb{E}_{(\phi',\mathbf{h},\mathbf{u}^{*})
                        \sim\mathcal{D}_n}
        \left[(1-\alpha_n)\min_{m=1,\ldots,M}\ell_m
          +\frac{\alpha_n}{M}\sum_{m=1}^{M}\ell_m\right],\\
    \alpha_n&=\max\left(0,1-\frac{n}{N}\right),
\end{aligned}
\label{eq:planning_distillation}
\end{equation}
where samples are drawn uniformly from $\mathcal{D}_n$ and $N$ is the total number of optimization steps. For each sampled tuple, the current head recomputes $\mathbf{U}=f_T(\phi',\mathbf{h})$. As training progresses, the early uniform supervision prevents collapse onto a single proposal while later winner-takes-all preserves multimodality. The expert, perception encoder, state conditioner, and feature model remain frozen. Execution rates and tracking are specified in Sec.~\ref{sec:distillation_implementation}.

\subsubsection{Scorer Alignment}
\label{sec:scoring_adaptation}
We align the scorer $f_S$ on the downstream benchmark NAVSIM Predictive Driver Model Score (PDMS). Let $b$ denote the NAVSIM evaluation context, including the reference scene and annotations required by the metric. The target for proposal $m$ is
\begin{equation}
    q^{*}_m=\operatorname{PDMS}(b,\mathbf{u}^{(m)}),
    \label{eq:scorer_targets}
\end{equation}
where $\operatorname{PDMS}$ denotes the benchmark's trajectory-scoring procedure~\cite{dauner2024navsimdatadrivennonreactiveautonomous}. Let $\mathcal{D}_{\mathrm{score}}$ contain tuples $(\phi,\mathbf{h},\mathbf{U},\mathbf{q}^{*})$, with $\phi$ the features used for alignment, $\mathbf{U}$ the candidate trajectories, and $\mathbf{q}^{*}=(q_m^{*})_{m=1}^{M}$ their PDMS targets. We fit the scorer through
\begin{equation}
\begin{aligned}
    \mathcal{L}_{\mathrm{score}}
      &=\mathbb{E}_{\mathcal{D}_{\mathrm{score}}}
        \left[\frac{1}{M}\sum_{m=1}^{M}
          \ell_{\mathrm{score}}(\widehat q_m,q_m^{*})\right],\\
    \widehat{\mathbf{q}}
      &=f_S(\phi,\mathbf{h},\mathbf{U}) = f_S(f_{\phi}(\mathbf{o}),\mathbf{h},\mathbf{U}),
\end{aligned}
\label{eq:scorer_alignment}
\end{equation}
where $\ell_{\mathrm{score}}$ compares a predicted scalar score with its target. The aligned scorer selects the proposal with the largest predicted score through Eq.~\ref{eq:proposal_selection}. Scorer alignment is conducted on real NAVSIM data using real latent features extracted by the driving model encoder, $\phi = f_{\phi}(\mathbf{o})$, while keeping the encoder $f_\phi$ and proposal-head $f_T$ parameters frozen and updating only the scorer head $f_S$.

\section{Experiments}
The following section reports benchmark results (Sec.~\ref{sec:leaderboard_eval}), ablations (Sec.~\ref{sec:diffusion_ablation}), and simulation speed (Sec.~\ref{sec:sim_speed}).

\subsection{Implementation}
\label{sec:implementation}
We describe the models and simulation setup used for expert training and closed-loop distillation below.

\PAR{E2E Model}
\label{sec:e2e_model}
For our experiments we use DrivoR~\cite{kirby2026drivor} and a DrivoR-BEV variant that replaces its DINO encoder with BEVFormer~\cite{li2022bevformer} as our driving model baselines, demonstrating SkipDreaming's perceptual representation flexibility
\cite{oquab2023dinov2,li2022bevformer,palladin2025samfusion,palladin2025lrs4fusion}. DrivoR features comprise 16 scene tokens per camera with 256 channels, while DrivoR-BEV produces a 16x16 BEV grid of 256 channels. DrivoR-BEV is trained following the same recipe as DrivoR.

\PAR{Vectorized Simulation}
\label{sec:vectorized_simulation}
We use PufferDrive~\cite{pufferdrive2025github} with 335,000 20s scenarios sampled from the nuPlan train split.

\PAR{State Encoder}
\label{sec:state_autoencoding}
Our state-encoder architecture follows the vectorized autoencoder with factorized attention proposed in ScenarioDreamer~\cite{rowe2025scenariodreamer}, where each lane and agent has an 8-dimensional latent representation. We also ablate a rasterized-state encoding using DINOv2~\cite{oquab2023dinov2} in Sec.~\ref{sec:diffusion_ablation}.

\PAR{Feature Model}
\label{sec:latent_feature_generation}
We instantiate $v_\theta$ with a diffusion transformer adapted from SVG~\cite{shi2026svg}, using state-token cross-attention in every other block. Ego status conditioning and flow time enter through adaptive layer normalization. Training uses paired nuPlan/NAVSIM states and cached DrivoR latent features, standardized using per-channel means and standard deviations.
We perform Euler integration with a shifted schedule $\tau=au/[1+(a-1)u]$, $u\sim\mathcal{U}(0,1)$, and $a=0.4$.  To maximize throughput, we perform 1-step distillation on the trained flow model\cite{liu2023flow}.

\PAR{Expert Training}
\label{sec:expert_implementation}
We train the expert with Proximal Policy Optimization (PPO)~\cite{schulman2017proximalpolicyoptimizationalgorithms} for 15 billion agent steps.
Actions are parameterized as 49 discrete longitudinal and lateral jerk commands.
The policy processes 64 nearby agents, 128 road elements, 10 traffic lights and a 28-dimensional ego and conditioning vector, containing reward preferences sampled uniformly per agent. The reward combines goal reaching, lane alignment, lane centering, forward motion, and penalties for at-fault collisions, off-road driving, traffic-light violations, speeding, reversing, discomfort, and elapsed time.
The policy receives a high-level navigation command, while explicit goal coordinates are masked. Training uses mixed play with a log-replay fraction of $0.1$.

Training uses a simulation timestep of $0.3$\,s and episodes of 67 steps. We use discount factor $\gamma=0.999$, GAE parameter $\lambda=0.95$, PPO clipping threshold $0.2$, entropy coefficient $0.01$, and value-loss coefficient $0.5$.

\PAR{Student Training}
\label{sec:distillation_implementation}
The student model predicts $M=64$ proposals, with $H=8$ poses at 2\,Hz over four seconds, centered at ego rear-axle frame. A linear-quadratic regulator (LQR) tracks it with a kinematic bicycle model at 10\,Hz. We train the student for 50 million agent steps.

\begin{table*}[!tb]
    \centering
    \caption{HUGSIM baseline results on \textit{official436}. \emph{Planned} is HUGSIM's HD-Score, \emph{Realized} the closed loop HD-Score, and \emph{Arc length} the arc-length realized HD-Score. Level and dataset columns report the  score over that subset (80 easy, 157 medium, 96 hard, 103 extreme; 88 nuScenes, 127 PandaSet, 113 KITTI-360, 108 Waymo). Bold/underlined values indicate the best/second-best result.}
    \vspace{-6pt}
    \resizebox{0.9\linewidth}{!}{
        \begin{tabular}{lccccccccccc}
        \toprule
        \multirow{2}{*}{\textbf{Method}} &
        \multicolumn{3}{c}{\textbf{HD-Score}} &
        \multicolumn{4}{c}{\textbf{Realized, by level}} &
        \multicolumn{4}{c}{\textbf{Realized, by dataset}} \\
        \cmidrule(lr){2-4}\cmidrule(lr){5-8}\cmidrule(lr){9-12}
        & \textbf{Planned} & \textbf{Realized} & \textbf{Arc length} &
        \textbf{E} & \textbf{M} & \textbf{H} & \textbf{X} &
        \textbf{nuScenes} & \textbf{PandaSet} & \textbf{KITTI-360} & \textbf{Waymo} \\
        \midrule        
        UniAD~\cite{hu2023_uniad} & 0.298 & 0.394 & 0.350 & 0.714 & 0.475 & 0.273 & 0.135 & 0.453 & 0.455 & 0.171 & \textbf{0.509} \\
        VAD~\cite{jiang2023vad} & 0.124 & 0.233 & 0.200 & 0.438 & 0.215 & 0.186 & 0.143 & 0.301 & 0.290 & 0.091 & 0.258 \\
        LTF~\cite{chitta2022transfuserimitationtransformerbasedsensor} & 0.209 & 0.306 & 0.268 & 0.603 & 0.276 & 0.198 & 0.222 & 0.410 & 0.396 & 0.130 & 0.299 \\
        TOAD~\cite{xu2026testtimetrajectoryoptimizationautonomous} & 0.361 & 0.418 & 0.371 & 0.753 & \underline{0.481} & 0.244 & 0.223 & 0.494 & 0.462 & 0.254 & \underline{0.474} \\
        GTRS~\cite{li2025generalizedtrajectoryscoringendtoend} & 0.344 & 0.411 & 0.364 & \underline{0.768} & 0.463 & 0.255 & 0.198 & \underline{0.501} & 0.437 & \underline{0.281} & 0.441 \\
        ZTRS~\cite{li2026zerohumandemonstrationendtoendautonomous} & 0.349 & 0.420 & 0.370 & \textbf{0.769} & 0.453 & \underline{0.295} & 0.214 & 0.486 & 0.458 & \textbf{0.320} & 0.425 \\
        GTRS-Aug~\cite{li2025generalizedtrajectoryscoringendtoend} & 0.289 & 0.361 & 0.317 & 0.732 & 0.355 & 0.216 & 0.218 & 0.442 & 0.427 & 0.238 & 0.347 \\
        DrivoR-ECO~\cite{zhang2026guidingendtoenddrivingmodels} & 0.329 & 0.392 & 0.347 & 0.732 & 0.425 & 0.226 & 0.233 & 0.430 & 0.446 & 0.224 & \underline{0.474} \\
        VaVAM~\cite{bartoccioni2025vavimvavam} & 0.134 & 0.293 & 0.257 & 0.484 & 0.357 & 0.200 & 0.134 & 0.407 & 0.366 & 0.198 & 0.215 \\
        VaVAM-ECO~\cite{zhang2026guidingendtoenddrivingmodels} & 0.252 & 0.322 & 0.284 & 0.510 & 0.375 & 0.238 & 0.175 & 0.470 & 0.396 & 0.221 & 0.221 \\
        \midrule
        \midrule
        DrivoR~\cite{kirby2026drivor} & 0.335 & 0.401 & 0.354 & 0.735 & 0.433 & 0.246 & \underline{0.236} & 0.434 & 0.458 & 0.253 & 0.460 \\
        DrivoR (w/ SimScale)~\cite{kirby2026drivor} & \textbf{0.397} & \underline{0.424} & \underline{0.377} & 0.696 & \textbf{0.518} & 0.244 & \underline{0.236} & 0.492 & \underline{0.514} & 0.235 & 0.460 \\
        Gigapixel-DrivoR~\cite{rowe2026gigapixel} & 0.335 & 0.385 & 0.341 & 0.711 & 0.464 & 0.241 & 0.147 & 0.493 & 0.374 & 0.244 & 0.459 \\
        \rowcolor{MidnightBlue!10}
        \textbf{SkipDreaming-DrivoR} & \underline{0.395} & \textbf{0.426} & \textbf{0.381} & 0.602 & 0.404 & \textbf{0.318} & \textbf{0.423} & \textbf{0.508} & \textbf{0.534} & 0.201 & 0.467 \\
        \bottomrule
        \end{tabular}
    }
    \label{tab:hugsim_garage}
\end{table*}

\begin{figure*}[t]
    \centering
    \vspace{-5pt}
    \includegraphics[width=\linewidth]{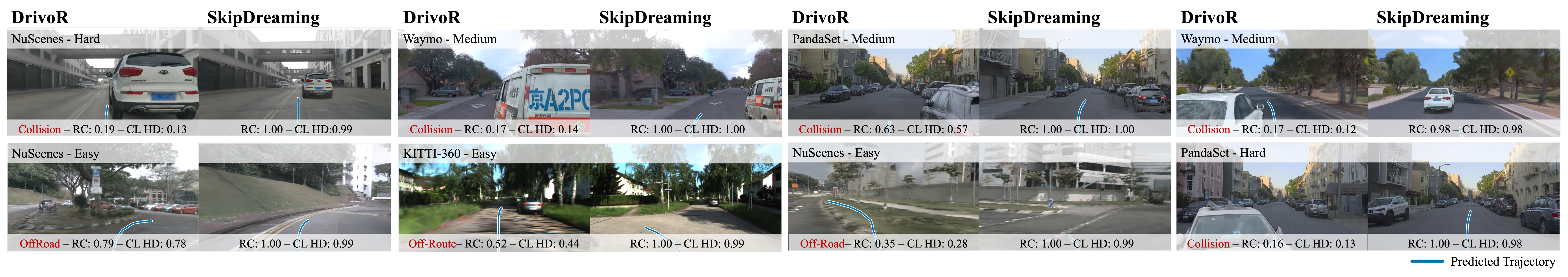}
    \vspace{-24pt}
    \caption{HUGSIM examples of SkipDreaming improving the baseline DrivoR over collisions, stopped vehicle overtakes, off-road and off-route failures, highlighting the corrective behavior learned through closed-loop training, reflected in the higher realized HD-Score.}
    \label{fig:qualitative_hugsim}
\end{figure*}

\subsection{Leaderboard Evaluation}
\label{sec:leaderboard_eval}
We evaluate the proposed framework on HUGSIM and NAVSIM v2. These evaluations test whether behavior learned in the E2E feature space transfers to driving from sensor observations. We compare SkipDreaming-DrivoR against DrivoR~\cite{kirby2026drivor}, its SimScale-augmented variant, and Gigapixel-DrivoR~\cite{rowe2026gigapixel}. These baselines cover imitation from logged trajectories, training with additional recovery data, and self-play with rendered observations.

\PAR{HUGSIM}
\label{sec:hugsim_results}
Table~\ref{tab:hugsim_garage} reports CL evaluation on HUGSIM~\cite{zhou2024hugsimrealtimephotorealisticclosedloop}, which reconstructs real driving scenes with 3D Gaussian Splatting. The policy receives camera observations and predicts a trajectory. The simulator applies the resulting control commands, updates the scene, and renders new observations. 
We report results on the official 436-scenarios split with Driving Score (HD-Score) and realized HD score from \cite{xiong2026terratransfer}: the first computes time-to-collision and comfort from the planned future trajectory while the latter evaluates these terms on the CL ego rollout.
Results are organized into Easy (E), Medium (M), Hard (H), and Extreme (X) scenarios. 

SkipDreaming-DrivoR obtains planned, realized, and arc-length HD-Scores of 0.395, 0.426, and 0.381, compared with 0.335, 0.401, and 0.354 for DrivoR, achieving the highest realized and arc-length. Realized HD-Score increases from 0.246 to 0.318 on Hard scenes and from 0.236 to 0.423 on Extreme scenes: on these scenes HUGSIM introduces adversarial actors~\cite{zhou2024hugsimrealtimephotorealisticclosedloop}, making recovery through successive control decisions important. Gains are consistent with training in simulation where the model is exposed to diverse agents and learns to correct its actions. Compared with Gigapixel's rendered training and perception adaptation~\cite{rowe2026gigapixel}, our feature interface helps preserve learned recovery behavior when returning to camera observations.

With additional SimScale data~\cite{tian2026simscalelearningdriverealworld}, DrivoR achieves comparable planned HD-Score performance. However, planned HD-Score evaluates the predicted trajectory rather than the executed driving behavior, which is captured by realized HD-Score~\cite{xiong2026terratransfer}. Our closed-loop training explicitly targets this distinction by learning to correct deviations from previous actions through repeated observation and replanning, achieving the highest realized HD-Score of 0.426.

Figure~\ref{fig:qualitative_hugsim} illustrates collision avoidance around obstructing cars and recovery near boundaries, where DrivoR fails. 

\begin{figure}[t]
    \centering
    \vspace{-10pt}
    \includegraphics[width=0.45\textwidth]{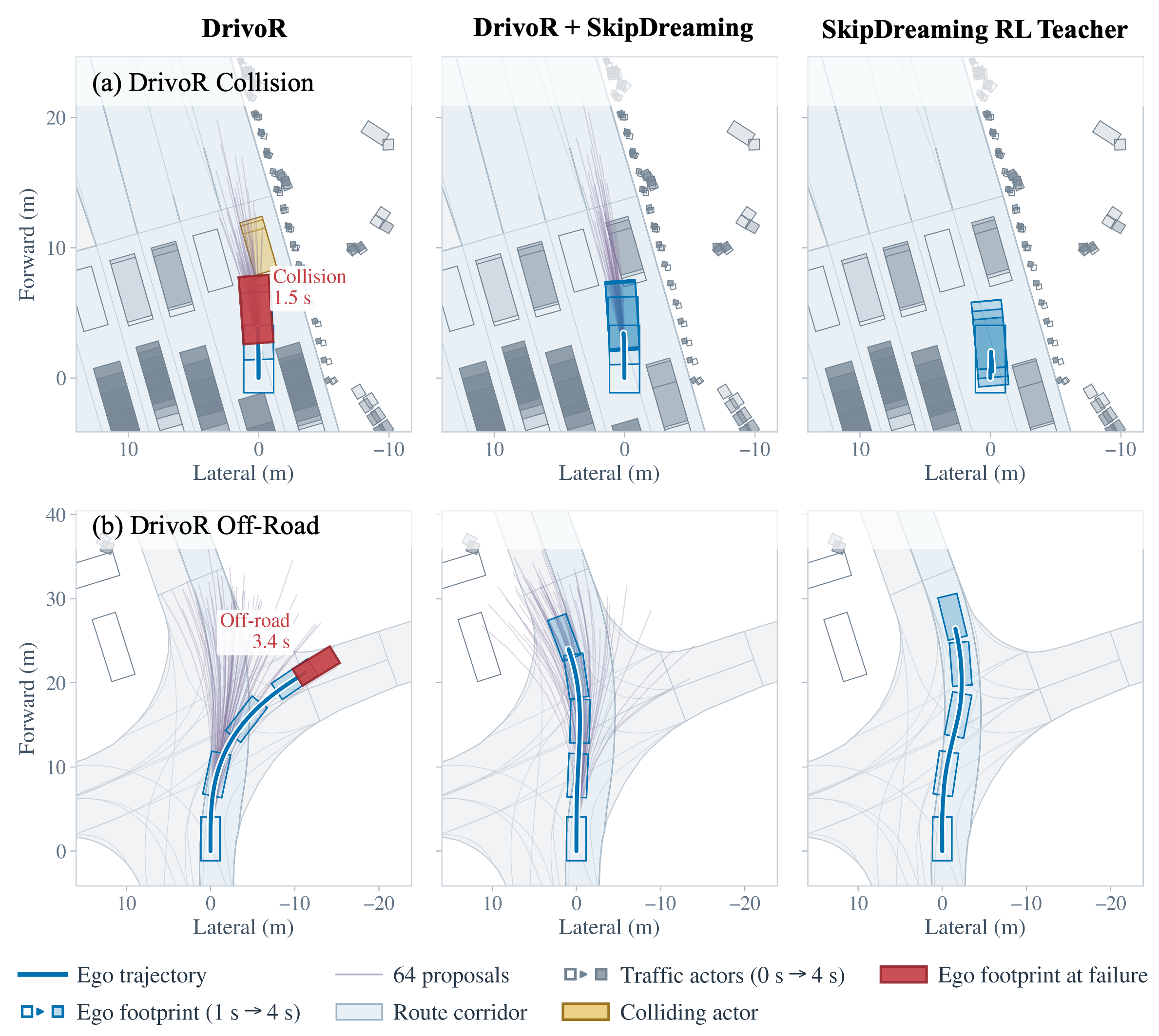}
    \vspace{-10pt}
    \caption{NAVSIMv2 qualitative comparison of DrivoR, SkipDreaming, and our RL teacher. Top and bottom rows show a collision and an off-road failure correctly avoided by SkipDreaming.}
    \label{fig:qualitative}
    \vspace{-15pt}
\end{figure}

\begin{table}[!tb]
    \centering
    \vspace{-10pt}
    \caption{NAVSIM v2 navhard results. S1 evaluates on logged poses, S2 uses perturbed data. EPDMS combines S1 and S2.}
    \vspace{-6pt}
    \setlength{\tabcolsep}{3pt}
    \resizebox{0.9\linewidth}{!}{
        \begin{tabular}{lcc@{\hspace{3pt}}c@{\hspace{3pt}}c}
        \toprule
        \textbf{Method} &
        \shortstack{SimScale\\free} &
        \textbf{EPDMS}$\uparrow$ &
        S1 $\uparrow$ &
        S2 $\uparrow$ \\
        LTF~\cite{chitta2022transfuserimitationtransformerbasedsensor} & $\checkmark$ & 25.1 & -- & -- \\
        RAP~\cite{feng2025rap} & $\checkmark$ & 39.6 & -- & -- \\
        ZTRS~\cite{li2026zerohumandemonstrationendtoendautonomous} & $\checkmark$ & 48.1 & -- & -- \\
        GuideFlow~\cite{liu2026guideflowconstraintguidedflowmatching} & $\checkmark$ & 51.5 & -- & -- \\
        SimScale~\cite{tian2026simscalelearningdriverealworld} & $\times$ & 53.2 & -- & -- \\
        \midrule 
        DrivoR~\cite{kirby2026drivor} & $\checkmark$ & 48.3 & 80.9 & 59.4 \\
        DrivoR (w/ SimScale)~\cite{kirby2026drivor} & $\times$ & 54.7 & 84.2 & 64.6 \\
        Gigapixel-DrivoR~\cite{rowe2026gigapixel} & $\checkmark$ & 50.1 & 77.8 & 63.5 \\
        \rowcolor{MidnightBlue!10}
        \textbf{SkipDreaming-DrivoR} & $\checkmark$ & 52.3 & 79.1 & 65.9 \\
        \midrule 
        DrivoR-BEV & $\checkmark$ & 47.4 & 80.9 & 58.6 \\
        \rowcolor{MidnightBlue!10}
        \textbf{SkipDreaming-DrivoR-BEV} & $\checkmark$ & 50.8 & 74.8 & 67.4 \\
        \end{tabular}
    }
    \label{tab:navsim_v2}
    \vspace{-10pt}
\end{table}

\PAR{NAVSIM v2}
\label{sec:navsimv2_results}
Table~\ref{tab:navsim_v2} reports evaluation on the NAVSIM v2~\cite{cao2025pseudosimulationautonomousdriving} \textit{navhard} two-stage pseudo-simulation protocol. Stage~1 uses logged data while Stage~2 uses synthetic observations from perturbed poses to assess recovery from deviations. We report per-stage scores and the Extended Predictive Driver Model Score (EPDMS).

SkipDreaming raises EPDMS from 48.3 to 52.3 for DrivoR and from 47.4 to 50.8 for DrivoR-BEV. Figure~\ref{fig:qualitative} shows examples where our model avoids the off-road and collision failures exhibited by baseline DrivoR. NAVSIM v2 uses pseudo-simulation: each predicted trajectory is executed without querying the policy again within that rollout, a setting that may favor SimScale's additionally explicitely mined high-EPDMS trajectories. Our closed-loop DAgger training does not optimize the EPDMS-specific objective but targets corrective behavior along the student's own rollouts, showcased by the higher Stage-2 score (65.9 for DrivoR and 67.4 for DrivoR-BEV).

\subsection{Latent Feature Generation}
\label{sec:diffusion_ablation}
In this section, we compare generators on feature quality, driving performance, and latency.

\begin{table}[!tb]
    \centering
    \caption{Latent feature generator ablations on 12,146 navtest samples. \textit{Vect.} uses vectorized states and the VAE; \textit{Rast.} uses rasterized images and DINOv2. \textit{Diff-25} uses 25 flow matching steps, \textit{Distill} uses 1 step, and \textit{Reg} uses regression. S and XL denote DiT sizes. All configurations use the same frozen DrivoR policy head. MSE, cosine similarity, and FID compare generated features with their real-feature targets. Bold and underline indicate best and second best per model size.}
    \vspace{-8pt}
    \label{tab:dit_combined_ablations}
    \setlength{\tabcolsep}{2pt}
    \scriptsize
    \resizebox{0.9\linewidth}{!}{
    \begin{tabular}{@{}lc|ccc|cccc@{}}
        \toprule
        \multirow{2}{*}{Metric} & \multirow{2}{*}{Base} &
        \multicolumn{3}{c|}{Vect. - XL} &
        \multicolumn{3}{c}{Vect. - S} & Rast. - S \\
        \cmidrule(lr){3-5}\cmidrule(lr){6-8}\cmidrule(lr){9-9}
        & & \shortstack{Diff-25} & \shortstack{Distill} &
        \shortstack{Reg} &
        \shortstack{Diff-25} &
        \shortstack{Distill} &
        \shortstack{Reg} & \shortstack{Reg} \\
        
        \midrule
        NC $\uparrow$ & 99.0 & 98.8 & 98.9 & 98.8 & 98.7 & 98.7 & 98.5 & 98.6 \\
        DAC $\uparrow$ & 98.4 & 98.1 & 98.1 & 97.8 & 98.1 & 98.0 & 97.7 & 97.3 \\
        EP $\uparrow$ & 85.2 & 85.9 & 85.9 & 85.5 & 85.4 & 85.3 & 85.4 & 85.3 \\
        TTC $\uparrow$ & 96.7 & 96.4 & 96.4 & 96.2 & 95.9 & 96.1 & 95.8 & 95.3 \\
        Comfort $\uparrow$ & 100.0 & 99.99 & 99.99 & 99.99 & 99.99 & 99.99 & 99.99 & 99.99 \\
        DDC $\uparrow$ & 97.8 & 97.0 & 97.1 & 97.3 & 97.0 & 97.2 & 97.0 & 96.8 \\
        Score $\uparrow$ & 91.4 & \textbf{91.4} & \underline{91.4} & 90.9 & \textbf{91.0} & \underline{90.9} & 90.6 & 90.2 \\
        \midrule
        MSE $\downarrow$ & 0.0 & \underline{0.099} & \textbf{0.098} & 0.105 & 0.124 & \underline{0.122} & \textbf{0.116} & 0.186 \\
        Cosine $\uparrow$ & 1.0 & \underline{0.967} & \underline{0.967} & 0.965 & 0.958 & \underline{0.959} & \textbf{0.961} & 0.937 \\
        FID $\downarrow$ & 0.00 & \textbf{9.6} & \underline{9.8} & 34.8 & \textbf{24.2} & \underline{28.5} & 56.3 & 350.7 \\
        \bottomrule
    \end{tabular}
    }
\end{table}

\begin{table}[t]
  \centering
  \caption{Latency (ms/batch) at batch size 8.
  VAE encodes vectorized states; DINO includes rasterization and DINOv2 encoding.
  Diff-25 uses 25 sampling steps; Diff-1 and Reg use one forward pass. Generation uses VAE encoding. Bold indicates the best.}
  \label{tab:dit_latency}
    \vspace{-8pt}
  \setlength{\tabcolsep}{2pt}
  \footnotesize
  \begin{minipage}[t]{0.66\linewidth}
  \begin{tabular*}{\linewidth}{@{\extracolsep{\fill}}ccccc@{}}
    \toprule
    \multicolumn{5}{@{}l}{\textbf{(a) Generation}} \\
    \midrule
    DiT & Params (M) & Diff-25 & Diff-1 & Reg \\
    \midrule
    S  & 36.8  & \textbf{303.9} & \textbf{13.8} & \textbf{13.8} \\
    B  & 146.1 & 395.7 & 16.0 & 16.0 \\
    L  & 511.2 & 1080.6 & 43.5 & 43.5 \\
    XL & 753.0 & 1444.4 & 58.9 & 58.9 \\
    \bottomrule
  \end{tabular*}
  \end{minipage}\hfill
  \begin{minipage}[t]{0.26\linewidth}
  \begin{tabular*}{\linewidth}{@{\extracolsep{\fill}}lc@{}}
    \toprule
    \multicolumn{2}{@{}l}{\textbf{(b) Conditioning}} \\
    \midrule
    Encoder & Latency \\
    \midrule
    VAE & \textbf{113.1} \\
    DINO & 1045.3 \\
    \bottomrule
  \end{tabular*}
  \end{minipage}
 \vspace{-10pt}
\end{table}

\PAR{Diffusion vs Regression}
Table~\ref{tab:dit_combined_ablations} compares three strategies for generating latent features: 25-step diffusion, its one-step distillation, and direct regression. Multi-step diffusion scores the lowest FID (9.6 DiT-XL), followed by one-step distillation (9.8 DiT-XL) and regression (34.8 DiT-XL), indicating a higher realism. For both S and XL sizes, distillation sacrifices some FID, while MSE and cosine distance expectantly remain near-identical, given that both models receive the same conditioning. Regression models (trained to predict outputs from inputs with no denoising task) achieve significantly worse FID than generative models -- regression tends to blur in the face of uncertainty. Regression produces slight gains in MSE and Cosine distance for the S model, but loses them at XL. Regression is simpler than denoising as the model only needs to attend to the condition, and does not need to produce different outputs at different levels of $\tau$. This simplicity is likely why regression benefits small models. Driving scores are better with generative models, highlighting the value of higher realism.

\PAR{Model Size} In Table~\ref{tab:dit_combined_ablations} we ablate model size. The DiT XL model achieves better overall performance than the small model, motivating us to use the XL model.

\PAR{Conditioning} In Table~\ref{tab:dit_combined_ablations} we explore two types of conditioning. \textit{Vect.} generates the control inputs by encoding the vectorized simulator state via the VAE of Sec.~\ref{sec:state_autoencoding}, while \textit{Rast.} renders the simulated states from the perspective of the ego vehicle's cameras (as in Gigapixel \cite{rowe2026gigapixel}) and encodes them via DINOv2. The VAE approach achieves better performance (0.116 MSE and 0.961 cosine similarity) than the rasterized approach (0.186 MSE and 0.937 cosine similarity) due to more informative simulator-state encoding.

\PAR{Latency} Table~\ref{tab:dit_latency} analyzes inference latency of the compared models. Table~\ref{tab:dit_latency}-(a) shows that 25 steps denoising is too slow for CL (304 ms for DiT-S, 1444 ms for DiT-XL). One step inference with distilled or regressed models is faster (14 ms for DiT-S and 59 ms for DiT-XL). Table~\ref{tab:dit_latency}-(b) shows the graph-based VAE conditioning faster inference (113 ms) compared to the rasterized approach (1045), where the state must be rasterized in image space and encoded by DINOv2. Note also that for single-step inference, the bottleneck is state encoding. As such, use of the much larger XL model results in a modest decrease in overall throughput.

\begin{figure}[t]
    \centering
    \includegraphics[width=0.4\textwidth]{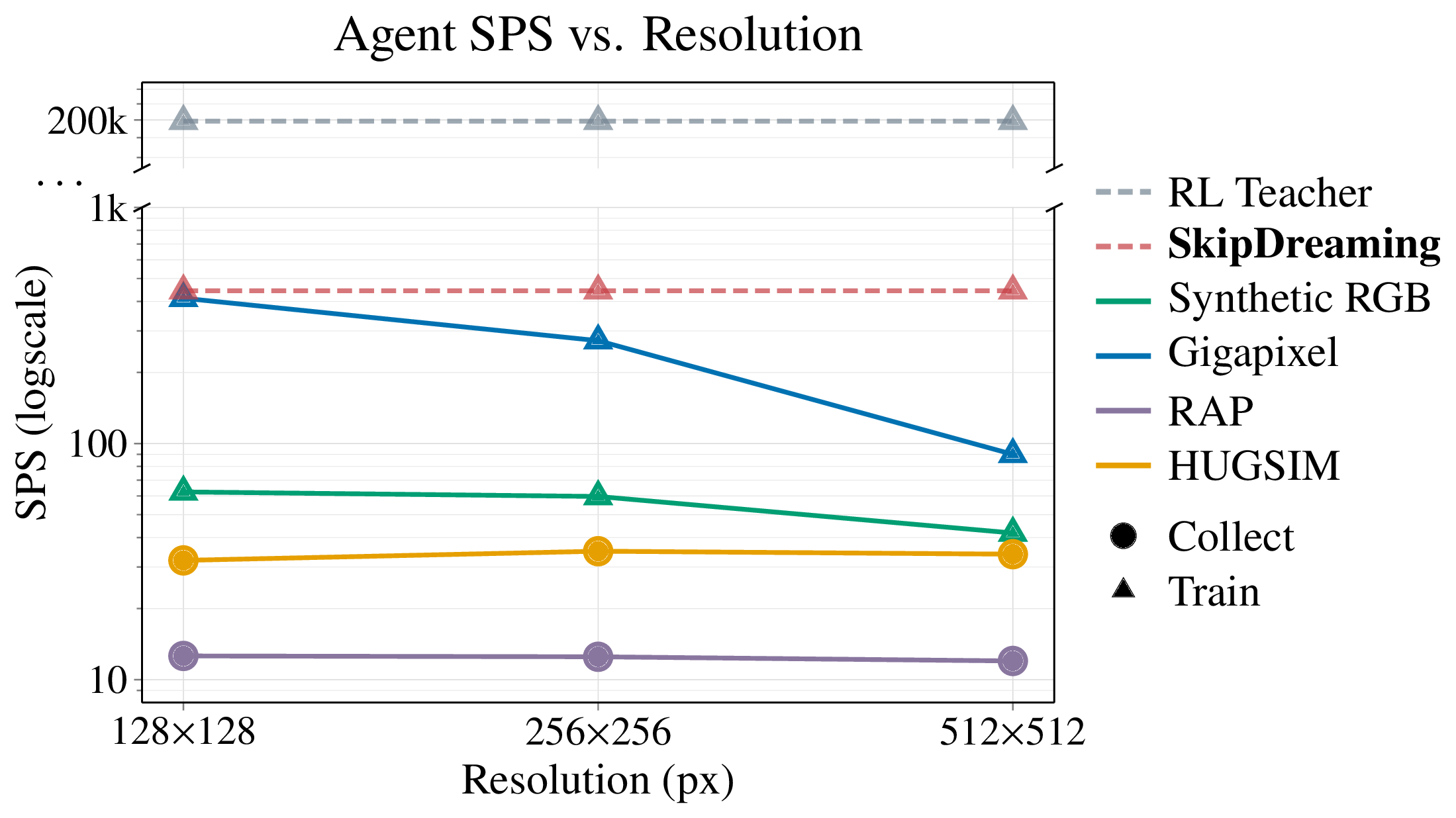}
    \vspace{-10pt}
    \caption{Simulation steps per seconds (SPS) per resolution on 8 NVIDIA A100 GPUs. \textit{Collect} isolates model rollout and rendering. \textit{Train} additionally includes training (teacher rollout for label generation, forward/backward passes, optimizer updates).}
    \label{fig:sps}
    \vspace{-10pt}
\end{figure}

\subsection{Simulation Throughput} 
\label{sec:sim_speed}
Fig.~\ref{fig:sps} compares simulation throughput in steps per second (SPS) at different image resolutions. Gaussian splatting and unbatched rendering limit HUGSIM ($\sim$30 SPS) and RAP ($\sim$12 SPS). Gigapixel renders four RGB images per step during CL training, so its cost grows with resolution. SkipDreaming uses vectorized latent encoding to sustain $\sim$500 SPS, outperforming Gigapixel at all tested resolutions.

\section{Conclusion}

We introduce \emph{SkipDreaming}, a renderless framework for scalable closed-loop training of E2E policies. SkipDreaming couples a vectorized physics simulator with a state-conditioned feature model bypassing image synthesis and allowing closed-loop policy learning in latent space.

Our experiments show that predicted features preserve downstream planning performance and the resulting policy improves NAVSIM v2 EPDMS over its imitation counterpart, from 48.3 to 52.3 for DrivoR and from 47.4 to 50.8 for DrivoR-BEV. On HUGSIM, it achieves the highest realized HD-Score (0.426), with a planned HD-Score of 0.395.

These results establish the perceptual feature space as an effective interface
between highly efficient structured simulation and sensor-based E2E driving policies.

\section*{Acknowledgements}
Felix Heide was supported by an NSF CAREER Award (2047359), a Packard Foundation Fellowship, a Sloan Research Fellowship, a Sony Young Faculty Award, a Project X Innovation Award, a Amazon Science Research Award, and a Bosch Research Award. Felix Heide is a co-founder of Algolux (now Torc Robotics), Head of AI at Torc Robotics, and a co-founder of Cephia AI.

{
  \small
  \bibliographystyle{ieeenat_fullname}
  \bibliography{main}
}

\end{document}